\pdfoutput=1
\documentclass[runningheads,orivec]{llncs}

\usepackage[T1]{fontenc}
\usepackage{newtxtext}
\usepackage[varvw]{newtxmath}
\usepackage{amsmath}
\usepackage{booktabs,microtype,placeins}
\usepackage{graphicx,xcolor}
\usepackage{pgfplots}
\pgfplotsset{compat=1.18}
\usepackage[normalem]{ulem}
\usepackage{soul}
\usepackage{algorithm}
\usepackage[noEnd=true,indLines=false]{algpseudocodex}
\usepackage{hyperref}
\usepackage[capitalise,noabbrev]{cleveref}
\makeatletter
\newcommand\ALG@linelabel[1]{\protected@edef\cref@currentlabel{[ALG@line][\arabic{ALG@line}][]\theALG@line}\ALG@origlabel{#1}}
\AtBeginEnvironment{algorithmic}{\def\@currentcounter{ALG@line}\let\ALG@origlabel\label\let\label\ALG@linelabel}
\makeatother
\crefname{ALG@line}{line}{lines}

\newcommand{\instname}[1]{\texttt{#1}}
\newcommand{\fmap}[1]{\overset{\scriptscriptstyle\rightarrow}{#1}}
\newcommand{\bmap}[1]{\overset{\scriptscriptstyle\leftarrow}{#1}}

\newif\ifselfnotes
\selfnotesfalse

\newcommand{\rulecount}{236}
\newcommand{\closurecount}{24}
\newcommand{\primalimprovementcount}{\bksimprovementcount}
\newcommand{\boundimprovementcount}{81}
\newcommand{\bksimprovementcount}{8}

\begin{document}

\title{AgenticGlobalizer: LLM-Assisted Recovery of Global Constraints from MIP Models}
\author{%
  Jip~J.~Dekker\inst{1,2}\orcidID{0000-0002-0053-6724} \and
  Edward~Lam\inst{3,1,2}\orcidID{0000-0002-4485-5014} \and
  Pierre~Le~Bodic\inst{1}\orcidID{0000-0003-0842-9533} \and
  Peter~J.~Stuckey\inst{1,2}\orcidID{0000-0003-2186-0459} \and
  Allen~Z.~Zhong\inst{1,2}\orcidID{0000-0001-8807-8600}}
\authorrunning{J. J. Dekker et al.}
\institute{Department of Data Science and Artificial Intelligence, Monash University, Australia\\
\email{\{jip.dekker,edward.lam,pierre.lebodic,\\peter.stuckey,allen.zhong\}@monash.edu}
\and
ARC Training Centre in Optimisation Technologies, Integrated Methodologies, and Applications (OPTIMA), Australia
\and
Gurobi Optimization}

\maketitle

\begin{abstract}
Global constraints in Constraint Programming (CP) allow users to declare high-level structure which
a CP solver handles using specialized algorithms.
In contrast, Mixed-Integer Programming (MIP) admits
only linear constraints,
which often obfuscate combinatorial structure and
can require expertise in polyhedral combinatorics to write a strong linearization that achieves high performance.
This paper presents an agentic loop based on large language models (LLMs)
that reformulates a MIP model in MPS format into a MiniZinc model that
uses global constraints, symmetry breaking, and presolve reductions.
The agents read only the original model file and solver logs to develop deterministic rules that decompile MPS into MiniZinc, each stated as a mathematical transformation whose soundness is proved in Lean.
The resulting rules run without further LLM calls.
Every solution is checked against the original model in exact rational arithmetic and satisfies all constraints within MIPLIB tolerances,
and more than half of the solutions satisfy all constraints with no violation at all.
Experimental results on the open problems of MIPLIB 2017
show that applying the rules and solving the reformulated MiniZinc models
with CP and MIP solvers closes \closurecount{} problems
and, on the remaining open problems,
improves the best known solution on \primalimprovementcount{} problems
and improves the best known lower bound on \boundimprovementcount{} problems.

\end{abstract}

\section{Introduction}

Combinatorial optimization problems can be solved
using a range of methods,
with
Mixed-Integer Programming (MIP) and Constraint Programming (CP)
being two of the most prominent
for modelling and black-box solving.

MIP optimizes a linear objective subject to
linear constraints and variable bounds, with some variables required
to take integer values.
The high-level combinatorial structure of a problem
is often obfuscated when written as linear constraints required for MIP.
For instance, a scheduling problem can be formulated using
one binary variable for each job and each time step,
and constraints that link the jobs through the time steps.
This modelling conceals the scheduling structure.

The choice of formulation strongly affects the performance of MIP solvers.
Poor linear formulations, such as big-M logical constraints,
can have weak linear programming (LP) relaxation bounds,
severely hindering search progress.
In scheduling, fractional solutions can
divide the execution of a task across multiple machines or time steps,
filling in excess capacity not realizable in practice.

In contrast,
\emph{global constraints} in CP describe a combinatorial structure that can be exploited
by whichever subroutine a solver implements internally,
instead of prescribing one particular linear formulation as in MIP.
The \texttt{disjunctive} global constraint prohibits
tasks from being executed at the same time.
Writing one global constraint is all that is required to
declare this scheduling structure.
By using global constraints,
CP models are generally more expressive
and more solver-agnostic than MIP models.

There has been considerable work on how to linearize global constraints effectively~\cite{belov-linearization}.
Using these linearizations,
modern CP modelling languages, such as MiniZinc~\cite{minizinc},
can automatically create strong MIP models from high-level CP models.
Recovering combinatorial structure from an existing MIP model reverses this process and creates an alternative, high-level model.
The resulting high-level model can then be solved by a CP solver
directly or by a MIP solver, perhaps linearizing
to a stronger formulation.
This recovery also enables legacy models to be rewritten
in a higher-level format.

This paper presents a method based on Large Language Models (LLMs) to
perform this reversal and
recover high-level combinatorial structure from opaque MIP models.
It is an agentic loop that
(1)~inspects a MIP model in MPS format for
combinatorial structure, global constraints, symmetries, or opportunities
for presolve reductions;
(2)~develops transformation rules that discover the combinatorial structure, symmetries, or presolving reductions;
(3)~implements the rules in a C++ reformulator that reads a MIP model in MPS format and outputs a MiniZinc model;
(4)~formalizes the rules as mathematical transformations in Lean, a computer proof assistant,
to prove that they are sound;
(5)~applies the discovered rules to then run CP and MIP solvers (CP-SAT~\cite{cpsatlp} and Gurobi~\cite{gurobi}) on the resulting MiniZinc model;
(6)~checks every solution against the original MPS model in exact arithmetic with the MIPLIB tolerance; and
(7)~monitors progress and triages to cancel or pursue further by returning to step 1.
The agents rely only on the input model, solver logs, and the knowledge stored in the LLM's weights, and do not use web search, literature search, or known solutions.
The rules and solution checker are deterministic C++ code that runs with no LLM calls.

Running this procedure on the MIPLIB 2017 problems open as of solution file version 37 finds
\rulecount{} rules.
The rules recover global constraints such as \texttt{disjunctive}, \texttt{cumulative}, and \texttt{diffn},
break symmetries,
replace continuous variables by integer variables without changing the optimal value,
and add bounds and cuts that are proved sound.
Experimental results show that
applying the rules and solving the reformulated MiniZinc models
closes \closurecount{} problems
and, on the remaining open problems,
improves the best known solutions on \bksimprovementcount{} problems
and
improves the best known lower bounds on \boundimprovementcount{} problems.
A notable result is that
linearizing the recovered global constraints can tighten the root LP bounds
in MIP solvers,
demonstrating the benefits of high-level modelling
over weak linear formulations.
The reformulated models are different but equivalent to the MIPLIB models, so the results do not compare solver performance on the benchmark models themselves.
\section{Related Work}

Our method draws on three lines of research: structure recovery from low-level models, LLMs for modelling and reformulation, and checking that reformulations are correct.

\paragraph{Recovering structure.}
Modelling systems such as MiniZinc~\cite{minizinc}, Savile Row~\cite{nightingale-savilerow-2017}, and Conjure~\cite{akgun-conjure-2022} compile high-level models downwards, and MiniZinc's linearization library~\cite{belov-linearization} turns global constraints into MIP formulations.
We work in the opposite direction.
Within MIP, structure detection has a long history.
A linear program that is a network problem in disguise can be detected and converted into a network flow problem~\cite{bixby-cunningham-1980}.
GCG reformulates a MIP by Dantzig--Wolfe decomposition and solves it by branch-and-price~\cite{gamrath-gcg-2010}, and the block structure that this reformulation needs can be detected automatically~\cite{bergner-dw-2015}.
Closer to global constraints, permutation structures in MIPs, which correspond to \texttt{alldifferent}-like assignments, can also be detected and used to speed up MIP solving~\cite{salvagnin-permutation-2014}.
These methods look for a fixed family of patterns, and the result mostly stays a linear model.
A SAT counterpart detects cardinality constraints in CNF~\cite{biere-cardinality-2014}.
In CP, Model Seeker~\cite{beldiceanu-modelseeker-2012} learns global constraint models from sample solutions, and constraint acquisition~\cite{bessiere-acquisition-2017} learns constraint networks from classified examples and queries to the user.
Globalizer~\cite{globalizing} analyses a model together with instance data and ranks candidate global constraints by sampled solutions, so its output is a list of suggestions for the modeller.
Closest to our work, an LLM agent can reconstruct a PySAT model from a DIMACS CNF and check each reconstruction for equivalence with a SAT solver~\cite{fichte-szeider-cnf}.
It recovers a missing source model, for example to find encoder bugs or to re-encode the problem.
This paper differs in three ways.
We start from MIP rather than CNF, distil what the agents learn into deterministic rules that run without LLM calls, and measure the effect of the recovered structure on solving open MIPLIB problems.

\paragraph{LLMs for modelling and reformulation.}
Most work on LLMs for optimization starts from a natural-language description of the problem, as in NL4Opt~\cite{ramamonjison-nl4opt-2023}, OptiMUS~\cite{optimus}, and FormuEvo~\cite{yuan-formuevo}.
Our input is an existing model without any description, and recent work also uses LLMs to improve such models.
For CP, agents can improve CPMpy models by rewriting them and testing the variants on training instances~\cite{voboril-agents}, and an LLM-guided evolutionary algorithm can search for reformulations that improve solver efficiency~\cite{michailidis-reformulation}.
An LLM can also propose redundant constraints for MiniZinc models, with Lean proofs that the model implies them~\cite{danzinger-minizinc-lean}.
For MIP, LLM agents design Lagrangian relaxations~\cite{sim-autolr} and generate constraint handlers for a MIP solver~\cite{xu-agentic-mip}.
These approaches stay within the model's own language.
We change the language: from linear constraints in MPS to global constraints in MiniZinc, which both CP and MIP solvers can then exploit.
LLM4MIP~\cite{huang-llm4mip} shares our target of open MIPLIB problems.
Its agents receive the MIPLIB incumbent, may search the web for problem background and previous attempts, and produce instance-specific heuristics, cuts, and proofs.
The authors note that most of their lower-bound claims require human verification.
Our agents see only the MPS file and solver logs, and their output is a set of rules that runs on new models without LLM calls.
The two are complementary: external knowledge could suggest further structures to add as rules under the same verification.

\paragraph{Trusting the reformulation.}
To check that a reformulation is correct, FLARE~\cite{robbins-flare} verifies MILP reformulations with LLM-based theorem proving, and EquivaMap~\cite{zhai-equivamap} checks equivalence on solved instances with an LLM-found map between the variables.
LeanCSP~\cite{manrique-leancsp} formalizes CP models in Lean, proves that reformulations such as symmetry breaking preserve satisfiability, and translates instances to MiniZinc and other solver formats so that the solver results can be checked in Lean.
Like LeanCSP and the Lean proofs of redundant constraints~\cite{danzinger-minizinc-lean}, we prove in Lean that each rule, stated as a mathematical transformation, is sound, but our rules act on models obtained from MIP models rather than on models written in Lean or MiniZinc.
The C++ code that implements the rules is tested, not verified.
Floating-point error can also invalidate solver results, which motivates safe bounds and exact rational MIP~\cite{neumaier-shcherbina-2004,cook-exact-2013,eifler-exact-2023}.
Each reported incumbent is mapped back to the original MPS model and checked in exact rational arithmetic against the MIPLIB tolerance, but lower bounds and optimality proofs rely on floating-point solvers.
\section{LLM-Assisted Rule Discovery}
\label{sec:agentic-reformulation}

A \emph{constraint optimization model} $P = \langle X, D, C, f \rangle$
is a tuple containing
a set $X$ of variables,
a domain $D(x)$ for every variable $x \in X$,
a set $C$ of constraints,
and
an objective function $f$ to minimize.
A MIP model has a linear objective, linear constraints,
and integer or real interval domains.
A CP model, expressed in MiniZinc,
can contain global constraints
and usually has finite integer domains.
A \emph{solution} of $P$ assigns a value in $D(x)$ to every variable $x \in X$
and satisfies every constraint in $C$.
Let $\mathrm{sol}(P)$ denote
the set of all solutions of $P$.

\subsection{Rules}
\label{sec:rule-def}

A \emph{rule} $r$ is a transformation on constraint optimization models
specified by structural preconditions,
a replacement for the variables, domains, constraints, or objective terms
identified by those preconditions,
and a backward map for reconstructing solutions.
\emph{Applying} a rule $r$ to a model $P = \langle X, D, C, f \rangle$
when $P$ satisfies its preconditions
produces a reformulated model $P' = \langle X', D', C', f' \rangle$.
Every rule $r$ is associated with a \emph{forward map} $\fmap{g}_r$ from assignments of $X$ to assignments of $X'$
and a \emph{backward map}
$\bmap{g}_r$ from assignments of $X'$ to assignments of $X$.

Rule $r$ is \emph{sound} if, for every such model $P$,
(1)~for every $s \in \mathrm{sol}(P)$, $\fmap{g}_r(s) \in \mathrm{sol}(P')$ and
$f'(\fmap{g}_r(s)) \leq f(s)$, and
(2)~for every $s' \in \mathrm{sol}(P')$,
$\bmap{g}_r(s') \in \mathrm{sol}(P)$ and $f(\bmap{g}_r(s')) = f'(s')$.
Condition~1 says that every solution of the original model has an equal or better solution in the reformulation.
Condition~2 states that every solution of the reformulation
can be mapped back to the original model with equal cost.
These two conditions guarantee four properties.
First, $P$ is feasible if and only if $P'$ is feasible,
as Condition~1 maps a solution $s$ of $P$ to the solution $\fmap{g}_r(s)$ of $P'$
and Condition~2 maps a solution $s'$ of $P'$ to the solution $\bmap{g}_r(s')$ of $P$.
Second, any valid lower bound $\mathrm{LB}$ for $P'$ is also valid for $P$
since
every solution $s$ of $P$ satisfies $f(s) \geq f'(\fmap{g}_r(s)) \geq \mathrm{LB}$.
Third, $P$ is unbounded if and only if $P'$ is unbounded,
as $f'(\fmap{g}_r(s)) \leq f(s)$ by Condition~1
and $f(\bmap{g}_r(s')) = f'(s')$ by Condition~2.
Fourth, one model has an optimum if and only if the other does,
with the same optimal value.
If $s'^*$ is optimal for $P'$, then for any $s \in \mathrm{sol}(P)$,
$f(\bmap{g}_r(s'^*)) = f'(s'^*) \leq f'(\fmap{g}_r(s)) \leq f(s)$,
so $\bmap{g}_r(s'^*)$ is optimal for $P$.
Conversely, if $s^*$ is optimal for $P$, then for any $s' \in \mathrm{sol}(P')$,
$f'(\fmap{g}_r(s^*)) \leq f(s^*) \leq f(\bmap{g}_r(s')) = f'(s')$,
so $\fmap{g}_r(s^*)$ is optimal for $P'$.

Soundness preserves unboundedness, infeasibility, and optimality
but not every feasible solution.
Symmetry breaking and dominance breaking can
discard solutions of $P$
since Condition~1 preserves a solution of $P'$ with no greater cost.
Composing two sound rules $r_1$ and $r_2$ is also sound,
with forward map $\fmap{g} = \fmap{g}_{r_2} \circ \fmap{g}_{r_1}$
and backward map $\bmap{g} = \bmap{g}_{r_1} \circ \bmap{g}_{r_2}$,
so applying any finite sequence of sound rules is sound by induction.

For example, consider a rule that recovers \texttt{alldifferent} from an assignment formulation.
Its preconditions match binary variables $x_{ij}$ for $i \in \{1, \ldots, n\}$ and $j \in \{1, \ldots, m\}$
satisfying $\sum_{j=1}^m x_{ij} = 1$ for each $i$ and $\sum_{i=1}^n x_{ij} \leq 1$ for each $j$.
The rule introduces integer variables $y_i \in \{1, \ldots, m\}$ subject to $\texttt{alldifferent}(y_1, \ldots, y_n)$,
rewrites any remaining occurrences of $x_{ij}$ as $\llbracket y_i = j \rrbracket$,
and removes $x$ and the matched linear constraints.
The forward map sets each $y_i$ to the unique $j$ with $x_{ij} = 1$.
The backward map recovers $x_{ij} = \llbracket y_i = j \rrbracket$.

\subsection{Rule discovery loop}

\begin{algorithm}[t]
    \caption{AgenticGlobalizer}
    \label{alg:discovery}
    \small
    \algrenewcommand\algorithmicforall{\textbf{parallel for}}
    \begin{algorithmic}[1]
    \Statex \textbf{Input:} Set $\mathcal P$ of MIP models
    \Statex \textbf{Output:} Set $\mathcal R$ of matching rules
    \State $\mathcal R \leftarrow \emptyset$ \label{line:init_R}
    \ForAll{$P_0 \in \mathcal P$} \label{line:main_loop}
        \State $P \leftarrow \text{none}$ \label{line:disc_init_P}
        \State $R \leftarrow \emptyset$ \label{line:disc_init_R}
        \Repeat \label{line:disc_repeat}
            \State Translate $P_0$ into MiniZinc model $P'$ with backward map $\bmap{g}$ using rules in $\mathcal R \cup R$ \label{line:disc_apply}
            \State Solve $P'$ \label{line:disc_solve}
            \State Check solutions of $P'$ in $P_0$ using $\bmap{g}$ \label{line:disc_check}
            \If{all solutions are correct and ($P = \text{none}$ or \Call{Agent}{$P'$ improves on $P$})} \label{line:disc_accept}
                \State $\mathcal R \leftarrow \mathcal R \cup R$ \label{line:disc_update_R}
                \State $P \leftarrow P'$ \label{line:disc_update_P}
            \EndIf
            \If{$P_0$ is solved or \Call{Agent}{decide to stop}} \label{line:disc_triage}
                \State \textbf{break} \label{line:disc_break}
            \EndIf
            \State $R \leftarrow$ \Call{Agent}{inspect $P_0$ and $P$ for unexploited structure and write candidate rules} \label{line:disc_write}
            \For{$r \in R$} \label{line:disc_for_r}
                \Repeat \label{line:disc_review_repeat}
                    \State \Call{Agent}{formalize $r$, $\fmap{g}_r$, and $\bmap{g}_r$ and prove soundness in Lean} \label{line:disc_prove}
                    \State \Call{Agent}{implement $r$ and $\bmap{g}_r$ in C++} \label{line:disc_impl}
                    \State \Call{Agent}{in a fresh context, check that Lean and C++ match $r$} \label{line:disc_review}
                \Until{Lean validates the proof and the review passes, or attempts are exhausted} \label{line:disc_review_until}
                \If{attempts are exhausted} \label{line:disc_if_exhausted}
                    \State $R \leftarrow R \setminus \{r\}$ \label{line:disc_remove}
                \EndIf
            \EndFor
        \Until{$R = \emptyset$} \label{line:disc_until}
    \EndFor
    \State \Return $\mathcal R$ \label{line:disc_return}
    \end{algorithmic}
\end{algorithm}

\Cref{alg:discovery} shows the method.
Only the \textsc{Agent} calls use an LLM.
The set $\mathcal R$ of rules is shared across all problems and iterations (\cref{line:init_R}).
\Cref{line:main_loop} is a non-deterministic parallel \texttt{for} loop
in which an LLM agent reformulates each original MIP model $P_0$,
starting with no current reformulation and no candidate rules (\cref{line:disc_init_P,line:disc_init_R}).

In the discovery loop (\cref{line:disc_repeat}),
\cref{line:disc_apply} translates $P_0$ into MiniZinc
and applies every matching rule in $\mathcal R \cup R$
to produce a MiniZinc model $P'$ and its backward map $\bmap{g}$,
using a deterministic C++ reformulator with no LLM calls.
\Cref{line:disc_solve} runs the solvers on $P'$ and records the upper bound, lower bound, and solver log.
\Cref{line:disc_check} reconstructs solutions to $P_0$ from solutions of $P'$ using $\bmap{g}$
and checks them against the constraints, variable bounds, and integrality constraints of $P_0$.
If all are feasible
and either no current reformulation $P$ exists yet
or the agent judges that $P'$ improves on $P$ overall in the upper bound, lower bound, and model size (\cref{line:disc_accept}),
\cref{line:disc_update_R,line:disc_update_P} merge the rules $R$ verified in the previous iteration into $\mathcal R$
and make $P'$ the current reformulation $P$.
\Cref{line:disc_triage,line:disc_break} exit the loop if $P$
proves optimality, infeasibility, or unboundedness of $P_0$,
or if the agent abandons $P_0$ after reading the solver log.
For example, if the lower bound stalls while the search tree grows to millions of conflicts or nodes,
the agent looks for missing global constraints, cuts, or symmetry breaking.
If the bounds stop improving across iterations and no exploitable structure remains,
the agent may stop the problem and redirect computing resources to more promising problems.

\Cref{line:disc_write} calls the agent to inspect $P_0$ and $P$
for global constraints, symmetries, dominance relations, or presolve reductions,
and to propose candidate rules $R$ that reformulate these structures.
For every $r \in R$, a correctness loop (\cref{line:disc_review_repeat})
calls the agent to formalize $r$, $\fmap{g}_r$, and $\bmap{g}_r$ and prove soundness in Lean (\cref{line:disc_prove}),
and to implement $r$ and $\bmap{g}_r$ in C++ by matching the structures (\cref{line:disc_impl}).
An independent agent then confirms that the Lean statement and the
C++ code match $r$, with no extra assumptions or missing conditions (\cref{line:disc_review}).
The loop repeats until both checks pass, and discards $r$ if attempts are exhausted
(\crefrange{line:disc_review_until}{line:disc_remove}).
The problem ends if no rule is proposed or survives verification (\cref{line:disc_until}),
and \cref{line:disc_return} returns $\mathcal R$.

\subsection{Verification and implementation}

\paragraph{Formal proofs.}
A rule $r$ enters $\mathcal R$ only after Lean accepts its soundness proof,
an independent agent confirms that the Lean statement and the C++ code match $r$,
and the next iteration accepts the reformulation that uses $r$ (\cref{line:disc_accept}).
Relying on an LLM for this review is the main limitation of the method,
because Lean checks only the formal statement, not whether it matches $r$ or the C++ code.
Consequently, the implementation of $\mathcal R$ becomes part of every lower bound and optimality proof for $P_0$.

\paragraph{C++ implementation and exact arithmetic.}
The discovered rules $\mathcal R$ are collected in a standalone deterministic C++23 reformulator
that runs with no LLM calls.
Given an original MPS file $P_0$,
it parses all data in exact rational arithmetic into a sparse row-and-column representation
and applies matching rules in $\mathcal R$ in a fixed single-pass order.
Each rule matches only the matrix structure, coefficients, and variable domains,
and never matches on variable or constraint names.
Each detector is implemented as a coroutine under a time limit,
and can yield when it is not making progress,
leaving the model unchanged for the other rules.
After all rules have been tried, the reformulator writes a MiniZinc model $P'$ and a corresponding backward map $\bmap{g}$.
Rational data are scaled to integers on pure integer models
and exported as floating-point numbers on mixed-integer models.

\paragraph{Solution acceptance.}
Solutions to $P'$ are mapped back to $P_0$ using the backward map $\bmap{g}$
and checked in rational arithmetic.
A solution is accepted when the violation of every linear constraint and variable bound
is at most $10^{-6} \max\{1, |b|\}$,
where $b$ is a right-hand side or variable bound,
and every integer variable is within $10^{-6}$ of an integer.
These conditions are
at least as tight as the official MIPLIB 2017 solution checker.
\section{Experimental Results}

We evaluate AgenticGlobalizer on open MIPLIB 2017 problems as follows.

\paragraph{Problems.}
The problem set consists of
212 MIPLIB 2017 problems open as of solution file version 37 \cite{miplib},
the latest release when the final experiments started.
Some are closed by LLM4MIP \cite{huang-llm4mip} but not yet officially validated.

\paragraph{Solvers and hardware.}
The reformulations are solved using MiniZinc 2.11.0 \cite{minizinc-2.11.0} with default settings.
Models with only finite domain integer variables and integer data are solved using both OR-Tools CP-SAT 9.15 \cite{cpsatlp}
and Gurobi 13.0.0 \cite{gurobi}.
Models with continuous variables, infinite domains, or fractional data are solved using Gurobi only.
All solvers run on a computing cluster
of Intel Xeon Gold 6338 servers
with 64 CPUs at 2.00 GHz and 512 GB memory.
Each run gets 15 threads and 120 GB of memory.

\paragraph{Agents and resource limits.}
The implementation uses Google Gemini 4 Neon agents at ``high'' reasoning.
An orchestrator agent continuously reprioritizes the problems
and dispatches up to 10 parallel worker agents, each tackling a single problem.
The implementation places a limit of 3 iterations of the discovery loop (\cref{line:disc_repeat}) per problem.
The first iteration aims to quickly triage each problem
using a solve time limit of 60 seconds.
The second iteration tests in 2 hours whether the rules are effective
or require a stronger reformulation.
The third iteration is the final evaluation over 24 hours.
The agents monitor progress by checking the solver
logs every 2 hours and cancelling if the search seems to stall.

\subsection{Discovered rules and model transformation}

The discovery loop finds \rulecount{} deterministic rules across four categories.
For each category,
\cref{tab:rules_overview} shows
the number of rules,
how many apply to two or more, one, or no problems (as they are superseded),
and the number of problems where any rule applies.

\begin{table}[t]
    \caption{The number of rules discovered by category and their applicability.}
    \label{tab:rules_overview}
    \centering
    \small
    \setlength{\tabcolsep}{6pt}
    \begin{tabular}{@{}lrrrrr@{}}
        \toprule
        & & \multicolumn{3}{c}{Applied in problems} & \\
        \cmidrule(lr){3-5}
        Category & Rules & $\geq 2$ & $1$ & $0$ & Problems matched\\
        \midrule
        Global constraints & 27 & 9 & 11 & 7 & 41\\
        Symmetry and dominance breaking & 30 & 10 & 8 & 12 & 100\\
        Presolve, variable, and domain reductions & 119 & 83 & 15 & 21 & 210\\
        Valid bounds, cuts, and unboundedness & 60 & 32 & 13 & 15 & 153\\
        \bottomrule
    \end{tabular}
\end{table}

The reformulator is run on a single thread
with a time limit of 1,000 seconds for every problem.
Of the 212 problems, 210 finish reformulating within the time limit,
with a median runtime of 6.65 seconds.
Across the 210 reformulated models,
181 of the \rulecount{} rules apply at least once,
and the remaining 55 are superseded by stronger rules
discovered later.
A median of 10 rules apply to each reformulated model.
Overall,
11 distinct global constraints appear
across 42 reformulated models,
including \texttt{table}, \texttt{diffn}, \texttt{cumulative},
\texttt{disjunctive}, \texttt{subcircuit}, and \texttt{element}.
\Cref{tab:rules_overview} counts 41 of these models,
as \instname{neos-3634244-kauru} receives its only global constraint, \texttt{value\_precede\_chain},
from a symmetry breaking rule.

Compared to the original MPS models,
the 210 reformulated MiniZinc models before linearization
contain a median of 6.8\% fewer variables
and 11.4\% fewer linear constraints,
halving the variables on 36 models and the linear constraints on 66.
Although MiniZinc's linearization adds auxiliary variables and rows,
Gurobi's presolve removes them again.
Across the 192 models that finish presolve,
the resulting models contain a median of 17.0\% fewer variables,
16.6\% fewer rows,
and 19.9\% fewer nonzeros than the original MPS models.

Gurobi is run on all 210 reformulated models.
CP-SAT is run on 81 of the 210 reformulated models,
comprising 38 with finite domains and integer data in their original model
and 43 that become finite-domain integer models with integer data
after the applied rules eliminate all continuous variables.

\subsection{Finding best known results}
\label{sec:best_known}

\Cref{tab:closed} lists the \closurecount{} problems closed,
of which
21 are optimal, 2 are infeasible, and 1 is unbounded.
Gurobi closes 12 problems.
CP-SAT closes 11 problems,
of which 6 take under 7 seconds.
Once one solver closes a problem, the agent stops the other,
so these counts do not show what the other solver could have closed.
The presolve rules close one more problem,
\instname{supportcase35},
in under 0.1 seconds, showing that it is unbounded
by finding
a feasible point and an unbounded direction over the continuous variables where the objective improves indefinitely.

\begin{table}[t]
    \caption{The closed problems, grouped by whether LLM4MIP also closes them.}
    \label{tab:closed}
    \centering
    \scriptsize
    \setlength{\tabcolsep}{5.5pt}
    \begin{tabular}{@{}lllrr@{}}
        \toprule
        Problem & Structure & Solver & Time (s) & Outcome\\
        \midrule
        \multicolumn{5}{@{}l}{\textit{Open in LLM4MIP (13 problems)}}\\
        \instname{gmut-76-50} & Presolve & Gurobi & $50{,}763.0$ & $-1.4 \times 10^7$\\
        \instname{graph40-20-1rand} & Cuts, presolve & CP-SAT & $1.5$ & $-15$\\
        \instname{hgms30} & Presolve & Gurobi & $1{,}677.9$ & $-4.4 \times 10^4$\\
        \instname{hgms62} & Presolve & Gurobi & $3{,}679.9$ & $-4.5 \times 10^4$\\
        \instname{milo-v12-6-r1-75-1} & Presolve & Gurobi & $84{,}925.0$ & $1.2 \times 10^6$\\
        \instname{neos-3603137-hoteo} & Symmetry, presolve & CP-SAT & $3{,}861.4$ & Infeasible\\
        \instname{ns1828997} & Dominance, cuts & Gurobi & $9{,}755.7$ & $8$\\
        \instname{sing5} & Symmetry, cuts & Gurobi & $5{,}115.7$ & $1.9 \times 10^7$\\
        \instname{snp-06-004-052} & Presolve & Gurobi & $262.4$ & $1.9 \times 10^9$\\
        \instname{snp-10-004-052} & Presolve & Gurobi & $536.3$ & $5.9 \times 10^9$\\
        \instname{tokyometro} & \texttt{table} & Gurobi & $7{,}201.1$ & $8{,}263.1$\\
        \instname{xmas10} & \texttt{subcircuit} & CP-SAT & $6{,}257.7$ & $-497$\\
        \instname{xmas10-2} & \texttt{subcircuit} & CP-SAT & $5{,}884.3$ & $-497$\\
        \midrule
        \multicolumn{5}{@{}l}{\textit{Closed by LLM4MIP (11 problems)}}\\
        \instname{allcolor58} & \texttt{table}, presolve & Gurobi & $44.3$ & $42$\\
        \instname{bppc6-06} & \texttt{cumulative} & CP-SAT & $2{,}731.3$ & $208$\\
        \instname{fhnw-binpack4-58} & \texttt{diffn\_k}, \texttt{cumulative} & CP-SAT & $0.9$ & Infeasible\\
        \instname{neos-2978205-isar} & Presolve & Gurobi & $2.0$ & $-11.9$\\
        \instname{neos-3009394-lami} & \texttt{alldifferent} & CP-SAT & $0.8$ & $5.5$\\
        \instname{neos-3682128-sandon} & \texttt{disjunctive}, symmetry & CP-SAT & $0.9$ & $3.5 \times 10^7$\\
        \instname{neos-4360552-sangro} & \texttt{table}, \texttt{alldifferent\_except\_0} & CP-SAT & $6.5$ & $-8$\\
        \instname{pizza27i} & Presolve & CP-SAT & $4.1$ & $7.0 \times 10^5$\\
        \instname{proteindesign121hz512p19} & \texttt{table} & CP-SAT & $157.6$ & $3{,}382$\\
        \instname{supportcase31} & Presolve & Gurobi & $16{,}157.4$ & $-3.7 \times 10^6$\\
        \instname{supportcase35} & Unbounded ray & Presolve & $<0.1$ & Unbounded\\
        \bottomrule
    \end{tabular}
\end{table}

AgenticGlobalizer finds
improved solutions to \bksimprovementcount{} of the 188 open problems in a comparison
against the best known solution (BKS)
from the official MIPLIB 2017 version 37
results
and from LLM4MIP \cite{huang-llm4mip}.
The method also finds improved lower bounds
to \boundimprovementcount{} of the remaining problems
when compared against the official MIPLIB records
and LLM4MIP or its 10-hour COPT baseline \cite{huang-llm4mip}.
Overall, 83 open problems improve at least one bound and 6 improve both.
No bounds are obtained on 12 problems within the time limit.

\subsection{Comparison against LLM4MIP}
\label{sec:llm4mip}

AgenticGlobalizer and LLM4MIP \cite{huang-llm4mip} show complementary strengths on the open problems.
AgenticGlobalizer closes 13 problems left open by LLM4MIP,
while LLM4MIP closes 37 problems left open by AgenticGlobalizer,
4 of which rely on floating-point tolerances (see \cref{sec:numerics}).
On the 151 problems left open by both methods,
AgenticGlobalizer obtains stronger lower bounds more often (94 against 49),
whereas LLM4MIP obtains stronger upper bounds more often (96 against 19).
The difference in strength
may be due to their scope.
LLM4MIP uses literature search,
incumbent solutions from version 36 of the MIPLIB 2017 solutions,
and custom code written for each problem,
which allows it to use known solutions and heuristics that AgenticGlobalizer does not have.

\subsection{Root LP bounds after linearization}

Linearizing the recovered global constraints can substantially tighten the root LP bound
but also worsen it.
\Cref{tab:root} shows these two cases
on six closed problems that cover a few common global constraints, including
\texttt{alldifferent}, \texttt{alldifferent\_except\_0}, \texttt{cumulative}, \texttt{disjunctive},
\texttt{element}, \texttt{subcircuit}, and \texttt{table}.

\begin{table}[t]
    \caption{Root LP bounds of the original model ($\mathrm{LB}_{\text{MPS}}$)
    and the linearized reformulation ($\mathrm{LB}_{\text{MZN}}$) against the optimal value $z^*$,
    with gap closed defined as $100 (\mathrm{LB}_{\text{MZN}} - \mathrm{LB}_{\text{MPS}}) / (z^* - \mathrm{LB}_{\text{MPS}})$.}
    \label{tab:root}
    \centering
    \scriptsize
    \setlength{\tabcolsep}{6pt}
    \begin{tabular}{@{}lrrrr@{}}
        \toprule
        Problem & $\mathrm{LB}_{\text{MPS}}$ & $\mathrm{LB}_{\text{MZN}}$ & $z^*$ & Gap closed (\%)\\
        \midrule
        \instname{neos-3682128-sandon} & $1.13 \times 10^7$ & $3.33 \times 10^7$
        & $3.47 \times 10^7$ & $94.0$\\
        \instname{neos-4360552-sangro} & $-29.50$ & $-11.00$ & $-8$ & $86.0$\\
        \instname{tokyometro} & $3{,}488.40$ & $5{,}562.97$ & $8{,}263.1$ & $43.4$\\
        \instname{bppc6-06} & $200.63$ & $201.00$ & $208$ & $5.0$\\
        \instname{neos-3009394-lami} & $0.64$ & $0.81$ & $5.5$ & $3.4$\\
        \instname{xmas10} & $-535.63$ & $-537.01$ & $-497$ & $-3.6$\\
        \bottomrule
    \end{tabular}
\end{table}

Linearizing \instname{neos-3682128-sandon}
with all rules except the \texttt{disjunctive} scheduling rule
closes only 7.1\% of the root LP gap.
Additionally enabling the \texttt{disjunctive} rule
raises the gap closed to 94.0\%.
On \instname{bppc6-06},
\instname{neos-3009394-lami},
and \instname{xmas10},
the root LP stays weak,
but CP-SAT closes all three problems
using dedicated propagators for \texttt{cumulative}, \texttt{alldifferent}, and \texttt{subcircuit}
respectively.
On \instname{xmas10},
the gap closed is negative because MiniZinc's linearization of \texttt{subcircuit}
produces a weaker root LP than the original single-commodity flow formulation.

\subsection{Solution checking and tolerance discrepancies}
\label{sec:numerics}

Feasible solutions are found in
180 of the 212 open problems.
The best solution for each of these 180 models is
mapped back to the original MPS model and
checked in exact rational arithmetic,
together with the exact unbounded ray on
\instname{supportcase35}.
Of these 180 reconstructed solutions,
99 have zero violation and
81 pass the MIPLIB tolerance of
$10^{-6} \max\{1, |b|\}$,
where $b$ is the corresponding
right-hand side or variable bound.

Checking the official MIPLIB 2017 version 37 solutions in
exact rational arithmetic
also exposes errors in published lower bounds from
LLM4MIP and its 10-hour COPT baseline \cite{huang-llm4mip}.
LLM4MIP's lower bounds exceed the objective value of known solutions
on \instname{neos-4292145-piako} and \instname{gasprod1-1}.
Furthermore, lower bounds from the 10-hour COPT baseline exceed known solutions
on \instname{proteindesign121hz512p19}, \instname{shs1014}, and \instname{shs1042}.
All five values are excluded from the lower-bound comparisons in our paper.

Exact arithmetic also reveals seven problems
where exact feasibility differs from feasibility under floating-point tolerances.
On five Genus problems,
the MPS file stores $1/3$ as $0.333333333333333$,
causing some integer assignments to violate linear constraints by $10^{-15}$.
In exact arithmetic,
this increases the optimal value from $-21$ to $-19$ on \instname{genus-sym-grafo5708-48}
and from $-23$ to $-21$ on \instname{genus-g31-8} and \instname{genus-sym-g31-8},
while the other two Genus problems remain open.
LLM4MIP reports the first three Genus problems as closed.
We exclude them from \cref{tab:closed}
because MIPLIB's $10^{-6}$ tolerance accepts those assignments,
yielding superoptimal objective values of $-21$ and $-23$.

On the remaining two of the seven problems,
a Farkas ray proves that \instname{gasprod1-1} is infeasible
in exact arithmetic,
even though its official solution of $291.52$ passes
tolerances,
which is the fourth problem that LLM4MIP closes
under floating-point tolerances.
On \instname{neos-4232544-orira},
rounding the integer variables of its official solution to
exact integers violates 117 constraints by up to $25$,
even though the unrounded solution passes the official MIPLIB checker.
\section{Highlighted Recovered Structures}
\label{sec:rules}

Each subsection below presents one discovered rule (\cref{sec:rule-def}):
the structure in the original MIP model, the CP model that replaces it,
and the maps between their solutions.

\subsection{From preemptive scheduling to \texttt{disjunctive} via dominance}

This rule detects a time-indexed single-machine scheduling structure that allows \emph{preemption},
where jobs can pause and resume.
When it can prove that some optimal schedule never preempts, the rule replaces it by \texttt{disjunctive}.
On \instname{neos-3682128-sandon}, the rule rewrites $4$ schedules with $60$ jobs into
\texttt{disjunctive} and removes $7{,}676$ variables and $13{,}620$ rows.
CP-SAT closes the problem with optimal objective $3.47 \times 10^7$ in $0.9$~s,
while COPT's lower bound is only $2.15 \times 10^7$ \cite{huang-llm4mip}.

\paragraph{Original model.}
Consider a time-indexed single-machine scheduling MIP \cite{sousa-wolsey-1992}
with a nonempty finite set $J$ of jobs and $T \geq 2$ time steps.
Each job $j \in J$ has a fixed integer duration $d_j \in \{2, \ldots, T\}$,
an integer deadline $\ell_j \in \{0, \ldots, T\}$, which may be a variable,
and a binary selection variable $y_j$.
Binary variables $c_{jt}$ indicate whether job $j$ runs in step $t$,
and binary variables $u_t$, for $t \geq 2$, detect \emph{setups}:
step $t$ is busy and step $t - 1$ is idle or runs another job.
The rule replaces only $c$ and $u$, which appear only in the constraints and objective below,
while $y$, $\ell$, and other variables may appear elsewhere.

The machine constraints are
\begin{align*}
    \sum_{t' = 1}^T c_{jt'} & = d_j y_j
    && \forall j \in J,
    && \text{(duration)} \\
    t c_{jt} & \leq \ell_j
    && \forall j \in J,\; t \in \{1, \ldots, T\},
    && \text{(deadline)} \\
    \sum_{i \in J} c_{it} & \leq 1
    && \forall t \in \{1, \ldots, T\},
    && \text{(machine capacity)} \\
    u_t & \geq c_{jt} - c_{j, t - 1}
    && \forall j \in J,\; t \in \{2, \ldots, T\}.
    && \text{(setup)}
\end{align*}
The first constraint does not force consecutive steps, so the MIP allows preemption.
The minimized objective contains the scheduling terms
$\sum_{t = 2}^T \gamma u_t + \sum_{j \in J} \sum_{t = 1}^T (\alpha - \beta t) c_{jt}$
with setup penalty $\gamma \in \mathbb Z^+$, base step cost $\alpha \in \mathbb Z$,
and late-step reward $\beta \in \mathbb Z_{\geq 0}$.

\paragraph{Dominance argument.}
As $\gamma > 0$, we can set $u_t = \max_{j \in J} \max(0, c_{jt} - c_{j, t - 1})$ for $t \geq 2$
at no extra cost, so $u_t = 1$ exactly at setups.
Suppose a selected job $j$ is preempted, so its steps form at least two maximal blocks
(\emph{runs}).
Let $W = [t_1, t_2]$ be its first run, of length $w$, and $t_3 > t_2 + 1$ the start of its next run.
The gap $H = [t_2 + 1, t_3 - 1]$ has length $h \geq 1$, $m \leq h$ busy steps, and no step of $j$.
An exchange swaps $W$ and $H$: $W$ moves to $[t_3 - w, t_3 - 1]$ and $H$ to $[t_1, t_3 - w - 1]$.
Durations and capacity are kept,
and deadlines hold as $H$ moves earlier and $W$ ends before $t_3 \leq \ell_j$.
The number of runs drops,
as $W$ joins the next run of $j$ and the rigid shift of $H$ splits no other run.
The cost does not increase.
$W$ moves $h$ steps later and the $m$ busy steps of $H$ move $w$ steps earlier,
so the linear cost changes by $\beta w (m - h) \leq 0$.
For setups, only the block boundaries change.
The setup at $t_3$ moves to $t_3 - w$,
and a setup at $t_1$ afterwards needs a busy first step of $H$ and $t_1 \geq 2$,
so $t_1$ and $t_2 + 1$ were both setups before.
Repeating the exchange thus ends in a non-preemptive schedule of no greater cost.

\paragraph{CP model.}
The rule replaces all $c_{jt}$ and $u_t$ by start times $x_j \in \{1, \ldots, T - d_j + 1\}$
with deadlines $(y_j = 1) \Rightarrow (x_j + d_j - 1 \leq \ell_j)$
and $\texttt{disjunctive}\bigl((x_j)_{j \in J}, (d_j y_j)_{j \in J}\bigr)$,
where unselected jobs have duration $0$.
Without preemption, setups occur only at job starts:
each selected job with $x_j \geq 2$ causes exactly one,
and \texttt{disjunctive} keeps the start steps of selected jobs distinct.
With $\alpha - \beta t$ summed over the $d_j$ steps of each job,
these $(c, u)$ terms become
\begin{equation*}
    \sum_{j \in J} y_j \bigl(\gamma \llbracket x_j \geq 2 \rrbracket + d_j \alpha - \beta d_j x_j - \beta d_j (d_j - 1) / 2\bigr),
\end{equation*}
linearizing $y_j \llbracket x_j \geq 2 \rrbracket$ with a binary indicator and $y_j x_j$ via standard big-M bounds.

\paragraph{Maps.}
The forward map applies exchanges until no job is preempted,
then sets $x_j$ to the start step of each selected job and to $1$ for each unselected job.
The backward map recovers
\begin{align*}
    c_{jt} &= \llbracket y_j = 1 \rrbracket \land \llbracket x_j \leq t \leq x_j + d_j - 1 \rrbracket, \\
    u_t &= \bigvee_{j \in J} \bigl(\llbracket y_j = 1 \rrbracket \land \llbracket x_j = t \rrbracket\bigr)
    && \forall t \in \{2, \ldots, T\}.
\end{align*}

\subsection{Replacing MIP symmetry breaking with \texttt{value\_precede\_chain}}
\label{sec:symmetry}

In graph- and face-colouring MIPs, interchangeable labels (colours) create many symmetric
copies of every solution.
Modellers often break this symmetry with a linear ordering chain on label-usage variables
\cite{pfetsch-rehn-2019}.
This chain orders labels by usage, which conflicts with the stronger CP constraint ordering
them by first appearance,
so the rule replaces the chain by the CP constraint
and restores the chain during solution reconstruction.
CP-SAT proves the optimum $-21$ in exact arithmetic
for \instname{genus-g31-8} and \instname{genus-sym-g31-8}
in $114.1$~s and $16.9$~s.
COPT's 10-hour lower bound on the original model is $-27$ \cite{huang-llm4mip}.
These two results are not counted as closures in \cref{tab:closed} because MIPLIB's
floating-point tolerances admit a $-23$ solution (\cref{sec:numerics}).

\paragraph{Original model.}
Consider $E$ items $e$ assigned $K$ labels $k$ via binary assignment variables $a_{k, e}$
with $\sum_{k = 1}^K a_{k, e} = 1$ for each item $e$.
Let $n_k = \sum_{e = 1}^E a_{k, e}$ denote the number of items with label $k$.
Binary usage variables $u_k$ satisfy $\alpha u_k \leq \beta n_k$ for constants $\alpha, \beta > 0$,
so label $k$ is used ($u_k = 1$) only if $n_k \geq \alpha / \beta$,
and a linear ordering chain $u_1 \geq u_2 \geq \cdots \geq u_K$ puts the used labels first.
The rule also applies when the usage variables or the chain are absent.
Independently of the chain, the model can contain \emph{guarded equalities}:
each tuple $(e_1, e_2, y, p)$ in a given set $T$, with binary variable $y$ and constant $p \in \{0, 1\}$,
requires $(y = p) \Rightarrow (a_{k, e_1} = a_{k, e_2})$ for each label $k$,
encoded as $2 K$ big-M constraints.
Renaming labels leaves these constraints unchanged.

\paragraph{CP model.}
The rule folds $a_{k, e}$ into integer label variables $\ell_e \in \{1, \ldots, K\}$,
where $\ell_e = k$ exactly when $a_{k, e} = 1$,
rewrites remaining occurrences of $a_{k, e}$ as $\llbracket \ell_e = k \rrbracket$,
and restricts each domain $D(\ell_e)$ to respect any tighter bounds on $a_{k, e}$.
The counts $n_k \in \{0, \ldots, E\}$ satisfy
$\texttt{global\_cardinality}\bigl((\ell_1, \ldots, \ell_E), \allowbreak (1, \ldots, K), \allowbreak (n_1, \ldots, n_K)\bigr)$.
Each usage constraint tightens to $\lceil \alpha / \beta \rceil u_k \leq n_k$ as $n_k$ is integer.
Each guarded equality becomes the single constraint $(y = p) \Rightarrow (\ell_{e_1} = \ell_{e_2})$.
If renaming labels in $a$, $u$, and $n$ together leaves the chain-free model unchanged,
the rule replaces the chain by \texttt{value\_precede\_chain} \cite{law-lee-precede-2004},
which requires each label $k + 1$ to appear in $\ell$ only after label $k$ first appears.
If only some labels are interchangeable, the rule keeps the chain
and posts this constraint within each group of two or more labels
with identical bounds, objective coefficients, and linear constraints.
This variant requires that $\ell$ appears in no global constraint other than \texttt{global\_cardinality}
and that no linear constraint on $a$ or $n$ other than the assignment rows mixes two labels.
A usage constraint contains $u_k$, which belongs to label $k$ only,
so labels with usage variables form groups of one and are never renamed.

\paragraph{Maps.}
The forward map renumbers labels in order of first appearance in $\ell_1, \ldots, \ell_E$,
puts unused labels last, and permutes $u$ and $n$ to match.
This satisfies \texttt{value\_precede\_chain}, and by the symmetry condition it keeps all other
constraints and the cost.
For a CP solution $\ell^{\text{sol}}$ without usage variables,
the backward map sets $a_{k, e} = \llbracket \ell^{\text{sol}}_e = k \rrbracket$ directly.
With usage variables $u^{\text{sol}}$, the backward map must restore the chain.
It renumbers the labels in descending order of $u^{\text{sol}}_k$, so the used labels come first,
and applies this permutation to $\ell^{\text{sol}}$, $u^{\text{sol}}$, and $n^{\text{sol}}$.
It then sets $a$ from the renumbered $\ell$, and all other constraints and the cost stay unchanged.
In the partial variant, the forward map renumbers by first appearance within each group
and permutes $n$ to match,
and the backward map sets $a$ directly, as the chain is kept.

\subsection{Hidden periodic scheduling and implied \texttt{cumulative}}
\label{sec:periodic}

Cyclic scheduling MIPs repeat a schedule every period of $T > 1$ time steps.
Some hide this period behind integer division by $T$,
and encode the resource capacity with big-M constraints over pairs of tasks
instead of a time-indexed matrix.
The rule recovers the time within the period and adds implied \texttt{cumulative} constraints.
On \instname{nag}, the recovered \texttt{cumulative} constraints let CP-SAT raise the best known
lower bound by $39\%$, from $550.54$ \cite{huang-llm4mip} to $765$,
by CP propagation alone,
as the root LP bound stays at $465$.

\paragraph{Original model.}
Each task $i \in I$ has an integer start time $x_i$, a demand $h_i \geq 0$,
and an integer $d_i \geq 0$, such that the task occupies $d_i + 1$ steps.
The MIP first splits $x_i$ into a period number $q_i = \lfloor x_i / T \rfloor$
and a \emph{phase} $o_i = x_i - T q_i \in \{0, \ldots, T - 1\}$, the time within the period.
It states this with $T q_i \leq x_i$ and either $x_i - T q_i \leq T - 1$, which keeps the phase in the period,
or, for a task with $d_i > 0$, the stronger $x_i + d_i - T q_i \leq T$, which bounds the end of the task.
It then encodes the resource capacity through overlaps.
Task $i$ occupies the interval $[o_i, o_i + d_i]$,
and for each ordered pair $(i, j)$ of distinct tasks, a binary variable $v_{ij}$ satisfies
\begin{equation*}
    o_i - o_j - d_j \leq M_2 v_{ij}
    \quad \text{and} \quad
    o_j - o_i + d_j + M_1 v_{ij} \leq M_1 - 1
\end{equation*}
for big-M constants $M_1$ and $M_2$.
As all terms are integer, $v_{ij} = 0$ exactly when $o_i \leq o_j + d_j$, that is, $i$ starts before $j$ ends,
so $v_{ij} = v_{ji} = 0$ exactly when the intervals of $i$ and $j$ overlap.
Load variables $\ell_i$ with $h_i \leq \ell_i \leq U$, for a shared capacity $U \geq 0$,
satisfy the accumulation constraints $\ell_i \geq \ell_j + h_i - M_3 (v_{ij} + v_{ji})$, for a big-M constant $M_3$,
which are active when tasks $i$ and $j$ overlap.
Finally, and independently of the schedule, the model contains mode selections:
$K$ binary variables $y_1, \ldots, y_K$ with $\sum_{k = 1}^K y_k = 1$
choose one of the integers $a_1, \ldots, a_K$ as the value $w = \sum_{k = 1}^K a_k y_k$,
where $w$ may appear in side constraints, eliminated $y_k$ appear nowhere else,
and any $y_k$ appearing outside is kept via $y_k = \llbracket c = k \rrbracket$ for the chosen mode $c \in \{1, \ldots, K\}$.

\paragraph{CP model.}
For the period split, the rule selects the period $T$ shared by the most pairs $(x_i, q_i)$,
provided that at least five pairs share this period.
It introduces phase variables $o_i \in \{0, \ldots, T - 1\}$ with $o_i = x_i - T q_i$,
substitutes $o_i$ for $x_i - T q_i$ throughout,
and adds $q_i \leq q_j$ for each constraint $x_i \leq x_j$ in the model, as division by $T$ keeps the order.
For the capacity, the rule keeps the big-M and accumulation constraints, and adds
\begin{equation*}
    \texttt{cumulative}\bigl((o_i)_{i \in I}, (d_i + 1)_{i \in I}, (h_i)_{i \in I}, U\bigr).
\end{equation*}
Read each accumulation constraint for $(i, j)$ as ``$j$ precedes $i$ in the load order''.
The \texttt{cumulative} constraint is implied if every pair of distinct tasks has such a
constraint and these orders have no cycle, so they order all tasks.
Take the tasks active at a time $t$ in this order, $i_1, \ldots, i_n$.
They overlap pairwise, so each $\ell_{i_p} \geq \ell_{i_{p - 1}} + h_{i_p}$ is active,
and with $\ell_{i_1} \geq h_{i_1}$ the sum gives $\sum_{p = 1}^n h_{i_p} \leq \ell_{i_n} \leq U$.
Each mode selection becomes an integer mode choice $c$
with $\texttt{table}\bigl((c, w), \{(1, a_1), \ldots, (K, a_K)\}\bigr)$,
and mode selections with the same values $a_1, \ldots, a_K$ share one table.

\paragraph{Maps.}
Because the new variables are defined from the original ones and \texttt{cumulative}
is implied, both maps are direct.
The forward map sets $o_i = x_i - T q_i$, and $c = k$ for the $k$ with $y_k = 1$.
The backward map sets $y_k = \llbracket c = k \rrbracket$ and drops $o$ and $c$.

\subsection{Collapsing distinct flow encodings into \texttt{subcircuit}}
\label{sec:xmas}

Different MIP formulations of the same combinatorial problem can collapse to one CP model
when a global constraint expresses the structure directly.
The problems \instname{xmas10} and \instname{xmas10-2} encode an induced path problem on a grid
with two different single-commodity flows,
which one rule reduces to a \texttt{subcircuit} model.
CP-SAT closes both at $-497$,
in $6{,}257.7$~s and $5{,}884.3$~s,
where LLM4MIP leaves $[-507, -497]$ and $[-515, -497]$.

\paragraph{Original model.}
Consider an undirected grid graph $G = (V, E)$ with neighbour sets $N(v)$
and two non-adjacent corners $o, t \in V$.
Binary variables $x_v$ select vertices, with $x_o = x_t = 1$, to minimize $-\sum_{v \in V} x_v$.
Degree constraints give each selected vertex other than $o$ and $t$ exactly two selected neighbours,
through $2 x_v + \sum_{w \in N(v)} x_w \leq 4$ and $\sum_{w \in N(v)} x_w - 2 x_v \geq 0$,
and give $o$ and $t$ exactly one, through $\sum_{w \in N(o)} x_w = 1$ and $\sum_{w \in N(t)} x_w = 1$.
The selected vertices thus form an induced path from $o$ to $t$,
a path without edges between non-consecutive vertices, plus any number of separate cycles.
For each edge $\{u, w\} \in E$, continuous flows $q_{uw}, q_{wu} \in [0, A]$,
for an arc capacity $A$, exclude these cycles:
each selected vertex must receive flow from a corner, and a separate cycle contains no corner.
Vertex capacities $\sum_{w \in N(v)} (q_{vw} + q_{wv}) \leq K x_v$, for a constant $K$,
force zero flow on unselected vertices.
\instname{xmas10-2} uses a \emph{single-corner flow}:
only $o$ sends flow, and every selected vertex $v \neq o$ keeps one unit of net inflow
through an equality balance.
\instname{xmas10} uses a \emph{two-corner flow}:
both corners can send flow, every selected interior vertex keeps one unit of net inflow
through a big-M inequality that is active when $x_v = 1$,
and $t$ receives one unit of incoming flow.

\paragraph{CP model.}
The rule recovers $G$ from the flow variables and checks that $A$ and $K$ are large enough
for the reconstructed arc and total vertex flows.
It introduces a successor variable $\mathit{succ}_v$ for every vertex not fixed to $0$ and fixes $\mathit{succ}_t = o$.
Each other domain is the set of neighbours of $v$ in $G$ not fixed to $0$ and $v$ itself if $x_v$ can be $0$, with $(\mathit{succ}_v = v) \Leftrightarrow (x_v = 0)$.
The rule posts $\texttt{subcircuit}(\mathit{succ})$ in place of all flow variables and constraints,
and keeps the degree constraints.
This constraint makes the selected vertices one circuit, and $\mathit{succ}_t = o$ closes the path
from $o$ to $t$ into this circuit, so no separate cycle remains.
The grid $G$ is bipartite with sides $V_0 \ni o$ and $V_1$, and a path from $o$ to $t$ alternates between them,
so the rule adds the parity constraint
$\sum_{v \in V_0} x_v - \sum_{v \in V_1} x_v = \llbracket t \in V_0 \rrbracket$.
For single-corner flow, the unit net inflows over $V \setminus \{o\}$ sum to the flow
that leaves $o$ along its one selected edge, which is at most $A$.
This gives the implied bound $\sum_{v \in V} x_v \leq A + 1$ on \instname{xmas10-2},
the only difference between the two reformulated models.

\paragraph{Maps.}
The forward map takes the selected path $o = v_0, v_1, \ldots, v_{\ell - 1} = t$,
sets $\mathit{succ}_{v_i} = v_{i + 1}$ for $i < \ell - 1$, $\mathit{succ}_t = o$,
and $\mathit{succ}_v = v$ for unselected vertices, and drops the flow variables.
The backward map follows $\mathit{succ}$ from $o$ to recover $v_0, \ldots, v_{\ell - 1}$,
and sets every flow not given below to $0$.
For single-corner flow, $o$ sends $\ell - 1$ units along the path,
with $q_{v_i v_{i + 1}} = \ell - 1 - i$ for $0 \leq i \leq \ell - 2$.
For two-corner flow, the path splits at $m = \lfloor (\ell - 2) / 2 \rfloor$.
The corner $o$ supplies $v_1, \ldots, v_m$ forward, with $q_{v_i v_{i + 1}} = m - i$ for $0 \leq i < m$.
The corner $t$ supplies $v_{m + 1}, \ldots, v_{\ell - 2}$ backward,
with $q_{t v_{\ell - 2}} = \ell - 1 - m$ and $q_{v_{i + 1} v_i} = i - m$ for $m < i \leq \ell - 3$,
and one unit returns to $t$ through $q_{v_{\ell - 2} t} = 1$.
\section{Conclusion}

This paper shows that LLM agents can discover rules
for reformulating MIP models in MPS format into MiniZinc models that capture combinatorial structure via global constraints.
The rules are implemented as deterministic transformations and can be applied without LLM calls.
Experiments show that this approach solves
\closurecount{} MIPLIB 2017 problems open as of version 37 of the official solution file,
and, on the remaining open problems,
finds improving solutions to \bksimprovementcount{} problems
and improving lower bounds to \boundimprovementcount{} problems.

A key finding is that writing combinatorial structure as global constraints
not only lets CP solvers exploit these structures
but also yields stronger linearizations for MIP solvers,
showing the benefit of
high-level modelling and strong automated linearizations even on well-curated benchmarks.

A limitation of the current framework is its reliance on agents
to write and review the rules and code.
Lean mechanically verifies every proof,
which certifies the statement but not its implementation.
Independent agents check that each statement matches the intended rule
without extra assumptions or unintended restrictions,
but this agentic review leaves room for claims to be misstated.
Future work should address this gap,
such as
by implementing the reformulator directly in Lean
or by using proof logging solvers.

\bibliographystyle{splncs04}

\end{document}